\def\ReLimbFinal{}
\documentclass[conference]{IEEEtran}
\ifdefined\pdfsuppressptexinfo\pdfsuppressptexinfo=-1\fi
\ifdefined\pdfinfoomitdate\pdfinfoomitdate=1\fi
\ifdefined\pdftrailerid\pdftrailerid{}\fi
\usepackage[T1]{fontenc}
\usepackage{times}
\usepackage[numbers,sort&compress]{natbib}
\usepackage{amsmath,amssymb,amsthm,booktabs,graphicx,capt-of,array,multirow}
\usepackage{xcolor}
\usepackage{url}

\usepackage[bookmarks=true,hidelinks]{hyperref}
\newcommand{\method}{ReLimb}
\hypersetup{pdfauthor={Zong Chen, Fei Pan, Xuebin Li, Xiang Zou, Yifei Jiang, Zhifei Teng, Bo Feng, Min Li, Zhouping Yin, Yiqun Li},pdftitle={ReLimb: Recovering Locomotion After Limb Loss with One Policy on a Wheel-Legged Robot}}
\newif\iffullversion
\newif\ifdraftmode
\ifdefined\ReLimbFinal\draftmodefalse\else\draftmodetrue\fi
\graphicspath{{./}}

\newcommand{\tbd}[2]{\typeout{TBD-ITEM \the\inputlineno: #1: \detokenize{#2}}%
  \ifdraftmode{\color{red}\textbf{[#1]}}\else\errmessage{Unresolved v13 placeholder #1: \detokenize{#2}}\fi}
\newcommand{\tbdmark}[1]{\typeout{TBD-ITEM \the\inputlineno: #1: claim to check}%
  \ifdraftmode\textsuperscript{\color{red}\textbf{#1?}}\else\errmessage{Unchecked v13 claim #1}\fi}
\newcommand{\tbdtext}[2]{\typeout{TBD-ITEM \the\inputlineno: #1: \detokenize{#2}}%
  \ifdraftmode{\color{red}[#1: #2]}\else\errmessage{Unwritten v13 sentence #1}\fi}

\newcommand{\figref}[1]{Fig.~\ref{#1}}
\newcommand{\secref}[1]{Sec.~\ref{#1}}

\newcommand{\VctrlGapAug}{+1.7}
\newcommand{\VctrlGapEq}{0.0}
\newcommand{\VctrlGapNoavg}{+20.0}
\newcommand{\VctrlProvisional}{0}

\newcommand{\WablNoLeadHard}{743 / 574}
\newcommand{\WablNoLeadMeanJA}{89.4}
\newcommand{\WablNoLeadMeanJB}{91.9}
\newcommand{\WablNoLeadStep}{920 / 574}

\newcommand{\WablRefHard}{959 / 960}
\newcommand{\WablRefMeanJB}{95.2}
\newcommand{\WablRefStep}{1149 / 1152}
\newcommand{\WallOneMin}{190}
\newcommand{\WasymMax}{0.3}
\newcommand{\WckAllOneGuided}{}
\newcommand{\WckAsymBeyond}{}
\newcommand{\WckDrScope}{}
\newcommand{\WckEoFour}{}
\newcommand{\WckHardRows}{}
\newcommand{\WckLimpSides}{}
\newcommand{\WckNoLead}{}
\newcommand{\WckOneLegSides}{}
\newcommand{\WckStumpHeld}{}
\newcommand{\WckTravelSame}{}
\newcommand{\WcovMeanJ}{97.3}
\newcommand{\WcovMeanJmir}{97.3}
\newcommand{\WcovMeanJseen}{97.2}
\newcommand{\WcsHistJ}{67.2}
\newcommand{\WcsHistSD}{2.5}
\newcommand{\WcsRefJ}{72.9}
\newcommand{\WcsRefSD}{0.6}
\newcommand{\WeOneBAllJ}{377}
\newcommand{\WeOneBAllN}{384}
\newcommand{\WeoMaxDrop}{0.4}
\newcommand{\WpcMax}{3.3}
\newcommand{\WseedsWord}{five}
\newcommand{\WtrFrontN}{384}
\newcommand{\WtrTroughMin}{0.73}
\newcommand{\WtravelAll}{0.92}
\newcommand{\WzUpdates}{23,000}
\def\figHonline{3.65cm}\def\figHoverview{5.85cm}\def\figWoverview{502pt}%
\newcommand{\hwslot}[4]{\typeout{HW-SLOT \the\inputlineno: #1: \detokenize{#4}}%
  \ifdraftmode\fbox{\parbox[c][#3][c]{\dimexpr#2-2\fboxsep-2\fboxrule\relax}{\centering\footnotesize\color{blue!70!black}[hardware slot #1]\\ #4}}%
  \else\errmessage{Hardware slot #1 is a placeholder, not a result}\fi}
\newcommand{\hwinline}[2]{\typeout{HW-SLOT \the\inputlineno: #1: \detokenize{#2}}%
  \ifdraftmode{\color{blue!70!black}[hardware slot #1: #2]}\else\errmessage{Hardware slot #1 is a placeholder, not a result}\fi}

\def\figHonline{5.2cm}%
\ifdraftmode\else\ifnum\VctrlProvisional>0 \errmessage{Control-suite numbers are provisional (see data/ctrl_status.txt); final build refused}\fi\fi
\newcommand{\pending}[2]{\typeout{PENDING-ITEM \the\inputlineno: #1: \detokenize{#2}}%
  \ifdraftmode{\color{red}[pending: #2]}\else\errmessage{Unresolved pending item #1: \detokenize{#2}}\fi}
\newcommand{\figbox}[3]{\IfFileExists{#1}{\includegraphics[width=#2]{#1}}{%
  \typeout{MISSING-FIGURE: \detokenize{#1}}\ifdraftmode\else\errmessage{Missing figure \detokenize{#1}}\fi
  \fbox{\parbox[c][#3][c]{\dimexpr#2-2\fboxsep-2\fboxrule\relax}{\centering\footnotesize\color{red}[pending: figure not yet available]}}}}
\newcommand{\figslot}[3]{\parbox[c][#3][c]{#2}{\centering\figbox{#1}{#2}{#3}}}
\usepackage{pifont}
\newcommand{\fstep}[1]{\ding{\numexpr171+#1\relax}}
\usepackage{xstring}

\newcommand{\seedone}[1]{\StrBefore{#1}{ /}\relax}
\newcommand{\seedtwo}[1]{\StrBehind{#1}{/ }\relax}
\space%
\fullversionfalse
\begin{document}
\newcommand{\teaserblock}{%
\setcounter{figure}{0}%
\begin{minipage}{\textwidth}\centering
\figbox{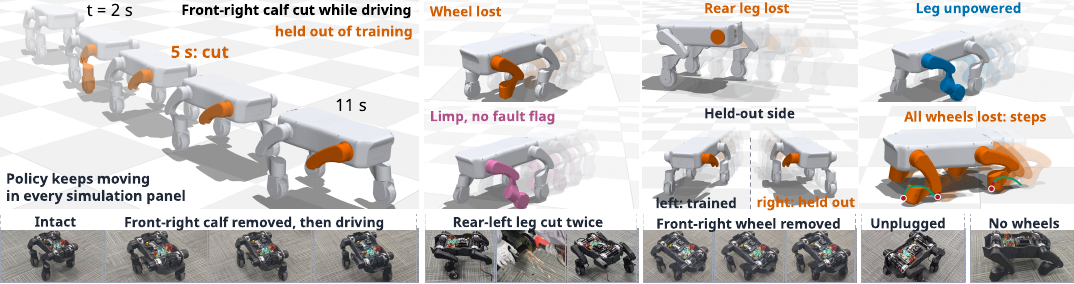}{\textwidth}{4.8cm}\captionof{figure}{\method{} in \emph{simulation} (top) and on \emph{hardware} (bottom). Simulation: logged episodes, older poses fainter. Hardware: each labeled part was removed or cut with the robot standing, or unplugged while it drove, with the policy running throughout. After the damage, the robot kept moving on command with the limbs it had left.}
\label{fig:teaser}
\end{minipage}\vspace{1mm}}
\makeatletter
\let\ReLimboldmaketitle\@maketitle
\renewcommand{\@maketitle}{\ReLimboldmaketitle\par\vspace{1mm}\teaserblock}
\makeatother
\space%
\title{\method{}: Recovering Locomotion After Limb Loss\\ with One Policy on a Wheel-Legged Robot}
\author{\IEEEauthorblockN{Zong Chen\textsuperscript{1}, Fei Pan\textsuperscript{1}, Xuebin Li\textsuperscript{2}, Xiang Zou\textsuperscript{2}, Yifei Jiang\textsuperscript{1},\\ Zhifei Teng\textsuperscript{1}, Bo Feng\textsuperscript{1}, Min Li\textsuperscript{1}, Zhouping Yin\textsuperscript{1}, Yiqun Li\textsuperscript{1,*}}
\IEEEauthorblockA{\textsuperscript{1}State Key Laboratory of Intelligent Manufacturing Equipment and Technology,\\ Huazhong University of Science and Technology, Wuhan, China\\
\textsuperscript{2}School of Mathematics, Harbin Institute of Technology, Harbin, China\\
\textsuperscript{*}Corresponding author: liyiqun@hust.edu.cn\\
Project page: \url{https://drgon-li.github.io/ReLimb/}}}
\maketitle
{\renewcommand{\thefootnote}{}\footnotetext{This is a preliminary version of \method{}; see the Note on This Version at the end of the paper.}}%
\begin{abstract}%
When a wheel-legged robot loses a wheel, a calf, or an entire leg, its dynamics, ground contacts, and motor feedback change abruptly. We test the hypothesis that when the motor bus flags the motors that have gone silent, recovery needs no long-context adaptation: a single policy observing only the last 0.1\,s of proprioception keeps the robot moving on command through such damage, switching from rolling to stepping when necessary. To build this policy, \method{}, we enforce exact left--right equivariance by averaging the policy output with its reflection under mirrored inputs, which transfers single-leg recovery trained only on the left directly to the unseen right side. For the hardest cases, a privileged teacher shares control early in training and withdraws as the policy succeeds, so even from random initialization it learns gaits an intact robot never uses. Finally, training directly on raw motor-bus readings with per-motor online flags as the only fault input keeps the robot under control through the moment a part fails. Across 448 simulated conditions covering 56 one- and two-leg damage classes and their mirrors, policies from five training seeds keep moving along the command in 95.8\,$\pm$\,1.4\% of episodes (\WcovMeanJ\% for the deployed policy, whose median surviving episode travels \WtravelAll\ of the commanded distance). A 1-s recurrent policy in the full training setup and MLP histories of up to 2\,s in a controlled setup do no better. On six bodies with altered left legs, five beyond the training randomization, the class-averaged gap between the trained and held-out sides stays within \WasymMax \% points\WckAsymBeyond. Removing privileged guidance lowers success on the hardest cases in both seeds tested\WckNoLead. In 22 hardware trials the robot never fell, including held-out right-leg damage, a leg cut with a grinder, and eight mid-drive cable pulls in which it held 0.88--1.14 of the commanded speed.\end{abstract}
\IEEEpeerreviewmaketitle
\section{Introduction}
\label{sec:intro}
Wheel-legged robots drive on their wheels and step over obstacles~\citep{lee2024wheeled}. In real use, however, hardware wears, and damage can bend or break it, up to the loss of part of a limb or an actuator, often far from any repair. Losing a wheel, a calf, or a whole leg shifts the body's mass and inertia and changes its ground contacts completely. A leg that carried load must now be lifted, the remaining joints must share its load, and a rolling robot may even have to step. Motor feedback misleads as well. The bus often keeps the last packet from a missing part, and motors left on a cut limb still swing the stump.

Learned controllers keep legged robots moving after a joint locks or a motor fails~\citep{liu2022limping,gravina2026fault}, and symmetry-based fault-tolerant policies handle joint faults~\citep{bao2025sgma,wei2025beyond}, but none of these faults changes the body itself. LocoFormer~\citep{liu2025locoformer} instead adapts in context to altered bodies from several seconds of history and shows cut lower legs qualitatively. We test the complementary regime: a known robot whose motor bus reports which motors have gone silent. We hypothesize that with these flags recovery needs no long-context adaptation: a policy reading only the last 0.1\,s of proprioception keeps the robot moving on command as often as policies with longer context. A recurrent or attention-based policy with 1--5\,s of context that, under the same training, raises success by more than 2 points overall or 10 points on one damage family would refute this; so far, MLP histories of up to 2\,s and a 1-s recurrent policy have done no better (\secref{sec:exp-online}). We build \method{} (\figref{fig:teaser}) to test it; each of its three components answers to one further hypothesis (\figref{fig:overview}).

\noindent\emph{The symmetry hypothesis.} A robot that has lost a left leg is no longer mirror-symmetric, but every left-leg loss has a right-side twin. \method{} makes the policy exactly left--right equivariant by averaging it with its mirror image and trains single-leg damage on the left side alone. On a mirror-symmetric model the two sides are then equal by construction. We hypothesize that the match survives real asymmetry, where hard equivariance has been argued to be fragile~\citep{mittal2024symmetry,su2024leveraging}: on bodies altered beyond the training randomization, by up to 20\% in mass or torque limit, the held-out side carries no systematic penalty, and training one side succeeds as often as mirror augmentation or training both sides. A class-averaged gap above 1 point, or an alternative that succeeds more often by more than 2 points, would refute this (\secref{sec:exp-sym}).

\noindent\emph{The guidance hypothesis.} Some damage calls for a gait the intact robot never uses, such as stepping on four wheel-less legs, which a policy finds unreliably by exploring on its own (Table~\ref{tab:ablation}). We hypothesize that when privileged guidance shares the executed action in the hardest cases and withdraws as the policy succeeds, the policy learns these gaits from random initialization and keeps them once it acts alone. Success without guidance within 10 points of guided success in the hardest cases would refute this (\secref{sec:exp-morph}).

\noindent\emph{The feedback hypothesis.} Removing a part does not take its motor off the bus at once. A silent motor holds its last reading, and its online flag goes offline only after a delay. We hypothesize that a policy reading feedback as the bus reports it, with that flag as its only fault input, keeps the robot moving through that delay and relies on the flag to switch gaits when it must. More than 5\% of episodes with a fall or a speed below half the command during the delay after a single-leg loss, or without stepping along the command once the four wheels alone are lost and flagged offline, would refute this (\secref{sec:exp-online}).

\space%
\section{Related Work}
\label{sec:related}
\paragraph*{Damage recovery and fault-tolerant locomotion}
Damaged robots have recovered by adapting a meta-learned dynamics model online~\citep{nagabandi2019learning}, by self-modeling~\citep{bongard2006resilient}, and by trial-and-error search~\citep{cully2015robots}. Fault-tolerant policies train with joint-level faults, handling locked joints with teacher--student distillation~\citep{liu2022limping} and unpowered joints with a short history and latent alignment~\citep{gravina2026fault}; others add explicit estimators~\citep{lee2025dreamflex} or infer changed dynamics from proprioceptive history~\citep{kumar2021rma}. LocoFormer~\citep{liu2025locoformer} trains a long-context Transformer on about 100k generated robots and shows such recoveries qualitatively. \method{} addresses the complementary case of a known robot with bus flags: it reads only the last 0.1\,s of proprioception, and we evaluate missing parts, limp joints, and power loss quantitatively.

\paragraph*{Privileged guidance}
Privileged teachers, or experts for fixed amputated bodies~\citep{yu2026agile}, are usually distilled into the deployed policy~\citep{lee2020terrain,liu2022limping}. Other methods shape the learner's experience instead, letting a guide run the early part of each episode~\citep{uchendu2023jsrl} or giving assistance that is withdrawn as the learner succeeds~\citep{tidd2020guided,yu2018symmetric}. DAgger~\citep{ross2011dagger} also shrinks the expert's share of data collection, but still learns by imitation. Our guidance changes only the executed action during training; the student's loss has no imitation term.

\paragraph*{Symmetry and equivariant policies}
Symmetric networks~\citep{abdolhosseini2019learning} and equivariant MDP networks~\citep{vanderpol2020mdp} build symmetry into the architecture, and a mirror-symmetry loss encourages it~\citep{yu2018symmetric}; we average the actor over the mirror group, as in~\citep{abdolhosseini2019learning,puny2022frame}. Mittal et al.~\citep{mittal2024symmetry} argue that strictly equivariant policies can backfire because real robots are not perfectly symmetric, and Su et al.~\citep{su2024leveraging} likewise find data augmentation more robust than hard equivariance to a slightly asymmetric body in bipedal walking. We test this concern on bodies altered beyond the training range, against augmentation (\secref{sec:exp-sym}). For fault tolerance, MS-PPO~\citep{wei2025beyond} trains an equivariant policy on all single-joint failures, and SGMA~\citep{bao2025sgma} trains on joint failures of one leg and covers the other legs through data augmentation and memory. In both, every faulted leg appears in training, directly or through augmented data; \method{} never trains the right-side twin of a single-leg damage.

\space%
\section{Problem Setting}
\label{sec:problem}
\begin{figure*}[t]
\centering
\figslot{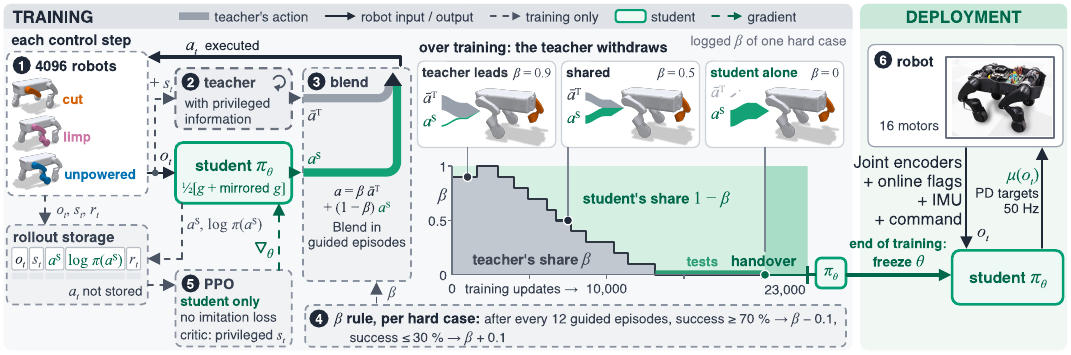}{\figWoverview}{\figHoverview}\caption{Training and deployment of \method{}. Teacher in grey, student in green; dashed paths exist only in training. \fstep{1}--\fstep{3}~Guided steps blend the two actions. \fstep{4}~In a hard case, $\beta$ falls as the student succeeds. \fstep{5}~PPO updates the student from stored samples. \fstep{6}~Only the student network runs at deployment.}
\label{fig:overview}
\end{figure*}
\paragraph*{Robot and damage}
The wheel-legged robot has four legs, front-left (FL), front-right (FR), rear-left (RL), and rear-right (RR), each with thigh, calf, steering, and wheel joints. The four motors of a leg are chained from thigh to wheel on one power-and-CAN cable, so unplugging the cable cuts power to everything downstream. The rear legs are translated copies of the front legs, so left--right reflection is the body's only symmetry. A robot can lose a leg's wheel (truncation level 1), its steering module and wheel (level 2), its calf as well (level 3, a thigh stump), or the whole leg (level 4). A motor can also go \emph{limp}, producing no torque while its encoder still reports, or become \emph{unpowered}, producing no torque and sending no packets.

\paragraph*{Recovery criterion}
Each evaluation episode lasts 20\,s, and damage strikes at reset (0\,s) or while moving (5\,s). An episode survives unless the body stays on the ground for 1\,s continuously or 2\,s in total, or tilts beyond $85^\circ$. Signed travel over a time window $I$ is
\begin{equation}
D(I)=\textstyle\sum_{t\in I}\operatorname{sign}(v^{\rm cmd}_x)\,v^{\rm head}_x(t)\,\Delta t,
\label{eq:travel}
\end{equation}
where $v^{\rm head}_x$ is the forward speed in the robot's heading frame. An episode meets the \emph{minimum-mobility criterion} $J$ if it survives and travels $D\ge0.25$\,m in each of the two post-damage windows 2--7\,s and 7--12\,s; $J$ also denotes the percentage of episodes that meet it. The \emph{travel ratio}, $D$ over 2--7\,s after damage divided by the 1.5\,m that a 0.3\,m/s command asks for, measures how much of the command is achieved. Each combination of damage class, command direction, and damage onset is a \emph{test condition}, evaluated over 192 episodes on flat ground (three evaluation seeds). The symmetry tests (altered bodies and sensor noise), the controlled experiments, and the damage-instant and stepping analyses (\secref{sec:exp-online}, \secref{sec:exp-morph}) use the stricter \emph{no-contact rule}, which ends an episode at any body contact; all others, Table~\ref{tab:ablation} included, use the survival rule.
\space%
\section{Method}
\label{sec:method}
\method{} is a single policy network, the \emph{student}, trained once from random initialization with PPO~\citep{schulman2017ppo} in simulation and deployed without its teacher (\figref{fig:overview}).

\paragraph*{Feedback as the bus delivers it}
When a part is lost or loses power, its motor's packets stop; the policy keeps receiving the last valid reading, and the motor's \emph{online flag} goes offline only 0.2\,s later; a limp motor's flag stays online. Simulated sensor outages in training also drop flags, so a dropped flag alone does not mean a part is missing. Each observation frame holds the IMU angular velocity and gravity vector, the motion command, joint states, the previous action, efference (last target minus cached reading), and the sixteen online flags. The policy reads the last five frames (0.1\,s) and, at 50\,Hz, writes twelve joint-position targets for PD control and four wheel-velocity targets into fixed slots; damage changes only how each slot acts on the body.

\begin{figure*}[t]
\centering
\figbox{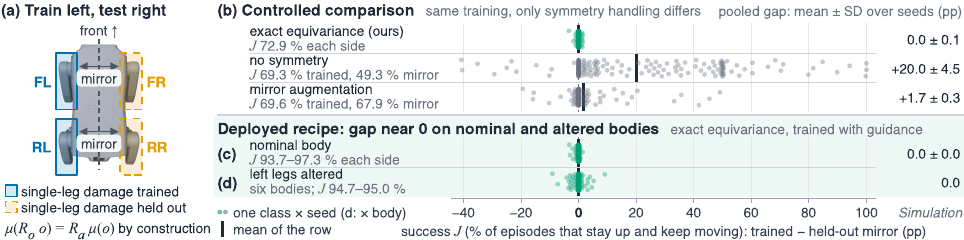}{0.9\textwidth}{4.1cm}
\caption{Training one side covers the other (simulation). (a)~Single-leg damage is trained on the left only; the right is held out. (b)--(d)~Each dot is one damage class in one seed ((d): one body): $J$ on the trained side minus $J$ on the held-out side. (b)~Three controlled arms that differ only in how symmetry is handled, three seeds each. (c)~\method{} over five seeds (survival rule). (d)~The deployed policy on six asymmetric bodies with only the left legs altered. (b), (d): no-contact rule.}
\label{fig:symmetry}
\end{figure*}

\begin{figure*}[t]
\centering
\figbox{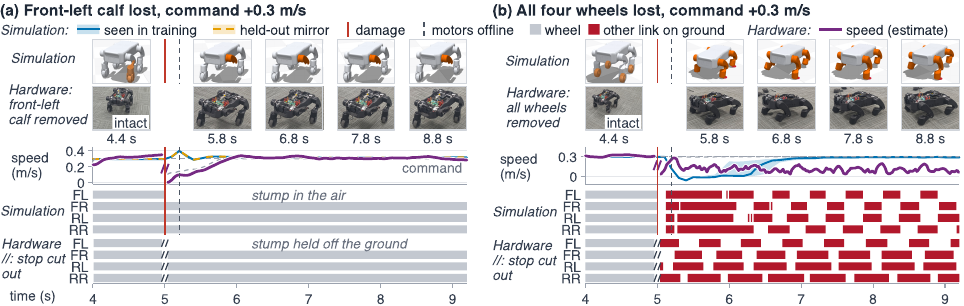}{0.9\textwidth}{\figHonline}\caption{The policy under damage, in simulation and on hardware. Simulation: damage at 5\,s while driving at $+0.3$\,m/s; median speed and one episode's leg contacts. Hardware: the robot was stopped for each removal; the traces join the driving before it to the motion after it at //, where the robot starts from rest. Purple: speed estimated from wheel speeds (a) or from leg kinematics and the IMU (b); thin dashed: command. (a)~Front-left calf lost. (b)~All four wheels lost.}
\label{fig:online}
\end{figure*}

\paragraph*{Exact left--right equivariance}
Let $R_o$ and $R_a$ be the signed permutation matrices that mirror an observation history and an action. They swap FL with FR and RL with RR and negate steering angles and lateral, roll, and yaw quantities, so $R_o^2=R_a^2=I$. With $g$ the actor network, input normalization included, the policy mean is
\begin{equation}
\mu(o)=\tfrac12\bigl[g(o)+R_a\,g(R_o\,o)\bigr].
\label{eq:average}
\end{equation}
Mirroring the input only swaps the two forward passes, so $\mu(R_oo)=R_a\mu(o)$ holds exactly for any weights, and mirrored joint pairs share the standard deviation $\sigma$. Inside $g$, an MLP encodes the history, and two linear heads estimate from this encoding each leg's truncation level and whether each motor has lost torque. The true damage state in simulation supervises these heads during training only; on the robot they see nothing but the same five frames. An action network then maps the encoding and both estimates to the mean of a Gaussian policy.

\paragraph*{Privileged guidance and hand-over}
Privileged guidance acts on a fixed set of \emph{hard cases}, each a training damage class paired with a command direction, none of them involving a held-out mirror class\WckHardRows. In half the episodes of a guided hard case, the robot executes the blended action
\begin{equation}
a=\beta\,\bar a^{\mathrm T}+(1-\beta)\,a^{\mathrm S},
\label{eq:blend}
\end{equation}
where $\bar a^{\mathrm T}$ is the guide's mean action and $a^{\mathrm S}$ is the student's sampled action. Each transition stores only $a^{\mathrm S}$ and its log-probability, so the guide's share becomes part of the student's environment and the PPO loss stays unchanged. The guidance weight $\beta$ starts high, falls when guided episodes succeed, and rises when they fail. Once $\beta$ reaches zero and the student also succeeds in unguided test episodes, the hard case is handed over and the student runs it alone for the rest of training. The guide is a privileged teacher that adds the simulator state to the student's inputs and is trained with PPO from scratch alongside the student.

\paragraph*{Training}
Training episodes mix intact bodies, damage at reset or while moving, truncations on several legs, and sensor outages. Every permanent single-leg damage class is trained on the left side only (FL or RL), and no mirror class is trained. The reward tracks velocity and yaw rate, rewards survival and posture, and penalizes falls, joint limits, effort, body or stump contact, stump slip, and short taps. Training runs in MuJoCo Warp with a privileged critic~\citep{pinto2018asymmetric} for \WzUpdates\ updates. A rule fixed before training evaluates every run at the later of its last two checkpoints (22,000 and 23,000 updates) that reaches a preset threshold in every condition of the hard set (\secref{sec:exp-morph}), or else at the one with more hard-set successes. Domain randomization samples each link and actuator independently (leg-link mass and inertia $\times$0.90--1.11, torque limits $\times$0.85--1.05), so every training body is asymmetric, while wheel radii and joint zero offsets stay fixed\WckDrScope.
\space%
\section{One Side Trained, Both Sides Covered}
\label{sec:exp-sym}
Mirror classes, never trained, succeed as often as their trained twins, on asymmetric bodies as well; without symmetry handling the held-out side falls 20.0 points behind.

\paragraph*{The held-out side matches}
We evaluate all 56 trained damage classes that have a distinct mirror (18 single-leg and 38 two-leg classes), together with their mirrors, under both command directions and both onsets, 448 test conditions in all. The deployed policy stays up and keeps moving along the command in \WcovMeanJ\% of episodes, \WcovMeanJseen\% on the trained side and \WcovMeanJmir\% on the held-out side; the five training seeds average 95.8\,$\pm$\,1.4\%. Averaged over all conditions, the median surviving episode travels \WtravelAll\ of the commanded distance, the same on both sides\WckTravelSame. A single-leg truncation at any level, from the wheel to the whole leg, meets the criterion in every episode on either side\WckOneLegSides. Yaw-rate commands, random damage times, wider randomization with sensor noise, and 0.5\,m/s commands change mean $J$ by at most \WeoMaxDrop\ points\WckEoFour.

\paragraph*{Robustness on asymmetric bodies}
Eq.~\eqref{eq:average} guarantees an untrained mirror class the expected success of its trained twin only on an exactly mirror-symmetric body, so we test six bodies that break the symmetry on purpose by altering only the left legs (mass and inertia $+20\%$, torque limit $-10\%$ or $-20\%$, wheel radius $+6\%$, a smaller change of all three, or joint zero offsets of $2^\circ$), five of which lie beyond the training randomization\WckAsymBeyond. Averaged over classes, on all six bodies and with sensor noise, $J$ on each side stays within \WasymMax\ points of its nominal-body value (94.8\%, no-contact rule), and so does the gap between the two sides (\figref{fig:symmetry}d). Single classes shift both ways, but the held-out side carries no systematic penalty.

\paragraph*{Mirror averaging closes the gap}
Three controlled arms isolate the cause: mirror averaging, no symmetry handling, and mirror augmentation. All train from random initialization on the same damage and reward, without guidance, for 8000 updates, three seeds per arm (\figref{fig:symmetry}b). With mirror averaging, the trained and mirrored sides succeed equally often, a gap of \VctrlGapEq\ points, at the highest success of the three arms (\WcsRefJ\% on each side, against at most 69.6\%). Without any symmetry handling, the mirrored side falls behind by \VctrlGapNoavg\ points. Mirror augmentation narrows the gap to \VctrlGapAug\ points without closing it. The six altered bodies leave this order unchanged: the seed-averaged gap stays within 0.2 points with mirror averaging, at an unchanged success of 72.8--72.9\%, against 19.4--20.7 and 0.8--1.8 points for the other two arms. With guidance and \WzUpdates\ updates, a network without the average that is trained and guided on both sides, with mirrored damage in half of its episodes, comes within 0.4 points of \method{}'s mean $J$ on each of two seeds, but its single classes differ between sides by up to 21.7 and 47.4 points, against at most \WpcMax\ points over the \WseedsWord\ seeds of the full \method{} (\figref{fig:symmetry}c).
\space%
\section{Feedback and Online Response}
\label{sec:exp-online}
\paragraph*{Transients and bus feedback}
When a front calf is cut while driving at $+0.3$\,m/s in simulation, the robot keeps moving through the 0.2\,s before the lost motors' flags go offline. Across all \WtrFrontN\ such episodes on the left and right, speed stays above \WtrTroughMin\ of the command and the stump never touches the ground\WckStumpHeld\ (\figref{fig:online}a). Masking signals one at a time during evaluation shows that the flags matter mainly where the gait has to change. After all four wheels are lost, when only stepping remains (\secref{sec:exp-morph}), masking the flags leaves no episode meeting the criterion, whereas the running policy passes at least 190 of 192 in each direction. A single leg cut to a thigh stump, by contrast, still passes in every episode with the flags masked. When the loss of all four wheels is reported 2\,s late, \WeOneBAllJ\ of \WeOneBAllN\ episodes still meet the criterion. The held reading matters as well: the policy is trained on the last reading of a silent motor, and substituting zeros at evaluation deepens the speed dip after a front leg loses power from 0.93 to $-0.27$ of the command. A limp joint, whose encoder keeps reporting and whose flag stays online, gives no fault signal at all, yet every episode still passes\WckLimpSides.

\paragraph*{Short versus long history}
In the controlled setting of \secref{sec:exp-sym}, MLP encoders reading 0.2, 0.5, 1, and 2\,s of history reach mean $J$ of 69.9\,$\pm$\,1.5, 66.7\,$\pm$\,4.3, \WcsHistJ\,$\pm$\,\WcsHistSD, and 61.7\,$\pm$\,5.3\%, against \WcsRefJ\,$\pm$\,\WcsRefSD\% at 0.1\,s (three seeds each; parameter count matched except at 1\,s). In the full setup, with guidance and \WzUpdates\ updates, a recurrent policy that summarizes 1\,s of history with a GRU ends 2.2 points below the 0.1-s policy trained with the same seed, and below it in each damage family (truncation, limp, unpowered).

\begin{figure}[t]
\centering
\figbox{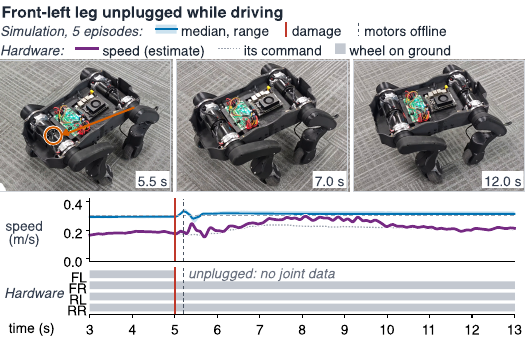}{\columnwidth}{5.75cm}
\caption{Front-left leg unplugged while driving. Blue: simulation at $+0.3$\,m/s (dashed: command), whole leg unpowered at 5\,s. Purple: hardware speed from three wheels (dotted: command), cable pulled below the thigh. Circle: connector.}
\label{fig:unplug}
\end{figure}

\paragraph*{Unplugged while driving, on the robot}
An operator pulled one leg's cable below its thigh motor while the robot drove forward at 0.18--0.30\,m/s, twice per leg. The calf, steering, and wheel motors went silent and their flags went offline 0.2\,s later, but the robot kept driving: from 0.5 to 3\,s after the pull its median speed, estimated from the other three wheels, was 0.88--1.14 times the command. It then drove on for 7--12\,s and reversed on command, without a fall (\figref{fig:unplug}).
\space%
\section{Stepping and Guidance}
\label{sec:exp-morph}
Losing all four wheels rules out rolling; the same weights then step, a gait learned reliably only with guidance.

\paragraph*{Rolling and stepping with one set of weights}
After all four wheels are lost while driving, the policies of all \WseedsWord\ training seeds meet the criterion in at least \WallOneMin\ of 192 episodes in each command direction (survival rule). The deployed policy steps in each of these episodes, with its diagonal legs swinging together, and its median speed in simulation is back at the command about 2\,s after the loss (\figref{fig:online}b). Losing all four wheels is a teacher-guided hard case in training\WckAllOneGuided, yet at deployment the student steps on its own, with no clock, phase input, or gait selector.

\begin{table}[t]
\centering\footnotesize\setlength{\tabcolsep}{2pt}
\caption{Guidance ablation.}
\label{tab:ablation}
\begin{tabular*}{\columnwidth}{@{\extracolsep{\fill}}lccc@{}}
\toprule
Training & hard (of 960) & stepping (of 1536) & mean $J$ (\%) \\
\midrule
\method{} (seed 1) & \seedone{\WablRefHard} & \seedone{\WablRefStep} & \WcovMeanJ \\ $\beta\equiv0$ (seed 1) & \seedone{\WablNoLeadHard} & \seedone{\WablNoLeadStep} & \WablNoLeadMeanJA \\
\midrule
\method{} (seed 2) & \seedtwo{\WablRefHard} & \seedtwo{\WablRefStep} & \WablRefMeanJB \\ $\beta\equiv0$ (seed 2) & \seedtwo{\WablNoLeadHard} & \seedtwo{\WablNoLeadStep} & \WablNoLeadMeanJB \\
\bottomrule
\end{tabular*}\\[2pt]
\parbox{\columnwidth}{\scriptsize Each pair shares a training seed; every run is read by the checkpoint rule of \secref{sec:method}, under the survival rule. $\beta\equiv0$: no guidance. Hard, stepping: episodes meeting the criterion; stepping: all four legs at truncation level 1, 2, or 3, both directions, damaged while moving, and level 3 from reset (four of these eight conditions are also in the hard set). Mean $J$: all 448 conditions. Seed 1 is the deployed policy.}
\end{table}

\paragraph*{Removing the guidance}
We compare training with and without privileged guidance at matched training seeds and \WzUpdates\ updates (Table~\ref{tab:ablation}). The hard set holds five of the hardest guided conditions, among them backing up on four thigh stumps; the stepping set holds eight with all four legs cut to the same level. With $\beta$ held at zero, guided episodes still start, but the robot executes only the student's own sampled action. Without guidance, all three measures drop on both seeds\WckNoLead.
\space%
\section{Hardware}
\label{sec:limits}
All 22 hardware trials run the deployed policy, without fine-tuning on the robot: the eight unplugging trials of \secref{sec:exp-online}; eight with a front wheel or a front calf removed while the robot stood with the policy running (each part twice per side); one earlier front-left cable pull; one in which a grinder cut the rear-left leg twice (\figref{fig:teaser}); and four without two or four wheels. The robot fell in none and after each damage moved forward and backward when commanded. Single-leg stumps stayed in the air, and wheel-less legs stepped.
\section{Conclusion}
\label{sec:conclusion}
A single frozen policy reading only the last 0.1\,s of proprioception keeps a wheel-legged robot moving on command in simulation after it loses a wheel, a calf, or a whole leg, and it did not fall in 22 hardware trials; no refutation condition of \secref{sec:intro} has been triggered so far. The full paper runs four planned tests. (i)~History: GRU and Transformer policies with 1-s and 5-s context in the full setup, with and without online flags, five seeds each; a gain over the 0.1-s policy of more than 2 points of mean $J$, or 10 points on a damage family, refutes the hypothesis, and the families that gain show what the flags leave unobserved. (ii)~Symmetry: the arms of \secref{sec:exp-sym} on growing asymmetries until the class-averaged gap exceeds 1 point, which locates where hard equivariance breaks, with per-class absolute gaps alongside, and paired left and right hardware trials scored by travel and heading. (iii)~Guidance: five seeds against $\beta\equiv0$ and distillation from the same teacher, plus an auxiliary-head ablation. (iv)~Feedback: a policy trained on zeroed readings and instantaneous flags, tested on the real bus signature with flag delays of 0--2\,s. It also gives the theory behind the mirror equivalence, the effect of asymmetric perturbations, and the action-blending hand-over.
\section*{Note on This Version}
This preprint is an early version of \method{}. It presents the problem, the method, and the key evidence, and is released to document the core ideas and their novelty. The complete paper, with the full experimental evaluation, ablations, implementation details, and further hardware results, will be released in subsequent revisions.
\section*{Acknowledgment}
This work was supported in part by the National Natural Science Foundation of China (General Program) under Grant No. 52675021 and the Fundamental and Interdisciplinary Disciplines Breakthrough Plan of the Ministry of Education of China (Humanoid Robotics Discipline Breakthrough Pilot Project) under Grant No. JYB2025XDXM208.
\space%
\label{body-end}
\bibliographystyle{plainnat}

\end{document}